\documentclass[conference]{IEEEtran}
\IEEEoverridecommandlockouts

\usepackage[english]{babel}
\usepackage[utf8]{inputenc}
\usepackage{booktabs} 
\usepackage{adjustbox}
\usepackage{array}
\usepackage{placeins}
\usepackage{comment}
\usepackage{threeparttable}
\usepackage{float}

\newcolumntype{L}[1]{>{\raggedright\arraybackslash}p{#1}}

\usepackage{url}
\usepackage{hyperref}

\usepackage{amsmath,amssymb,amsfonts}
\usepackage{mathtools}

\usepackage{dsbda-style}

\IfPackageLoaded{todonotes}{}{\usepackage{todonotes}}
\presetkeys{todonotes}
    {disable}{}

\usepackage{todonotes}

\usepackage{nomencl}
\makenomenclature

\begin{document}

\title{Extending the Discrete Key-Value Bottleneck\\ for Continual NLP}

\author{\IEEEauthorblockN{Paul Böck}
\IEEEauthorblockA{
\textit{University of Ulm}\\
Ulm, Germany \\
paul.boeck@uni-ulm.de}
\and
\IEEEauthorblockN{Julia Fellmeth}
\IEEEauthorblockA{
\textit{University of Ulm}\\
Ulm, Germany \\
julia.fellmeth@uni-ulm.de}
\and
\IEEEauthorblockN{Ilja Sukhanov}
\IEEEauthorblockA{
\textit{University of Ulm}\\
Ulm, Germany \\
ilja.sukhanov@uni-ulm.de}
\and
\IEEEauthorblockN{Ansgar Scherp}
\IEEEauthorblockA{
\textit{University of Ulm}\\
Ulm, Germany \\
ansgar.scherp@uni-ulm.de}
}

\maketitle

\begin{abstract}
The Discrete Key-Value Bottleneck (DKVB) replaces continuous encoder representations with a set of learnable discrete key-value pairs, enabling efficient compression and interpretable memory-like behavior. It has shown promising performance in single-task classification benchmarks in NLP, but several of its aspects remain unexplored. We extend the DKVB for NLP along three dimensions relevant for multi-task and continual learning settings: First, we generalize the existing top-$1$ key retrieval mechanism to a distance-weighted top-$k$ key retrieval. Second, we study key usage statistics across tasks and examine simple strategies for updating rarely/never used keys. Third, we analyze how DKVB handles regression-style tasks by casting them into a binned classification problem with intervals. Our top-$k$ analysis shows that selecting multiple keys can moderately improve domain-incremental learning (DIL), whereas its effect in class-incremental learning (CIL) and task-incremental learning (TIL) remains limited. The key-reinitialization experiments show that refreshing underutilized keys can improve performance in TIL and, to a smaller extent, CIL. Finally, our experiments indicate that binning is generally a viable method to handle regression tasks with the DKVB, although the performance is somewhat sensitive to the datasets and dataset splits.

 Code: \url{https://github.com/IljaSukhanov/continual-nlp}
\end{abstract}

\begin{IEEEkeywords}
Discrete Key-Value Bottleneck, continual learning, Retrieval Strategies, Key Updates, Language Models.
\end{IEEEkeywords}

\section{Introduction}

Continual learning (CL) is still a major challenge in natural language processing (NLP), as models that are trained sequentially on new data often suffer from the risk of catastrophic forgetting, meaning that previously learned knowledge is overwritten \cite{diera2025efficient}. Although large language models (LLMs) have recently attracted a lot of attention due to their strong zero-shot capabilities, smaller encoder-only language models, such as BERT (Bidirectional Encoder Representations from Transformers) \cite{devlin2019bert}, remain the model of choice for many NLP tasks, especially text classification. When sufficient labeled data is available, encoder-based models such as BERT often provide a strong performance-efficiency trade-off \cite{diera2025efficient}. Since they are typically pre-trained on large-scale corpora, they can be adapted to many downstream tasks with relatively little architectural overhead, typically by adding and fine-tuning a task-specific output layer \cite{devlin2019bert}.

We propose a deeper investigation into the Discrete Key-Value Bottleneck (DKVB), originally introduced for class-incremental learning in computer vision \cite{diera2025efficient, trauble2023discrete}. 
The DKVB model follows an encode–bottleneck–decode architecture and addresses catastrophic forgetting by updating a discrete set of key-value pairs in a localized and input-dependent manner, without relying on explicit parameter isolation or dynamically growing architectures \cite{diera2025efficient, trauble2023discrete}. 
The solution so far is based on a top-$1$ nearest key selection, while it is not clear whether considering the nearest $k$ keys might improve the results.

Applying DKVB to NLP poses specific challenges, mainly due to the sequential structure of text and the high dimensionality of language representations~\cite{diera2025efficient}.
Although previous work shows that DKVB can reduce forgetting, it remains unclear how sensitive its core mechanisms are to different design choices and how they should be configured for stable performance in challenging continual learning settings~\cite{diera2025efficient}.

In this work, we analyze and optimize central components of the DKVB with the goal of improving stability, representation usage, and efficiency in NLP-based continual learning. Our contributions are organized along three research questions:

\begin{itemize}

\item Top-$k$ keys (RQ~1): 
How does the choice of $k>1$ in the top-$k$ retrieval mechanism affect stability, representation diversity, and performance in continual learning scenarios, in contrast to the existing top-$1$ solution? 

\item Dead keys and key reinitialization (RQ~2): 
Can a usage-based reinitialization strategy for rarely or never-activated keys improve capacity utilization and stability in continual learning?
We investigate a simple priority-based approach in which key usage is tracked during training and a fixed fraction of the least-used keys (e.\,g., 5–10\%) is periodically selected for reinitialization, independently per codebook, where each codebook is a fixed table of learnable key–value pairs that defines the discrete representations used in the bottleneck. 

\item Regression as Classification (RQ~3): 
So far, the DKVB has been used for classification tasks but not for regression.
We cast regression into a classification task on small subintervals of the value range of the regression, following Raffel \etal~\cite{raffel2020exploring}.
\end{itemize}

\section{Related Work}

Continual learning has been extensively explored in NLP, leading to a wide range of methods aimed at alleviating catastrophic forgetting, such as regularization-based techniques, replay-based strategies, and architectural adaptations~\cite{diera2025efficient}. 
Despite their effectiveness, many of these approaches incur considerable computational or memory costs, for instance, by relying on large replay buffers~\cite{chaudhry2019continual,buzzega2020dark}, which undermine the efficiency advantages of encoder-based language models. 
To address this, bottleneck-based approaches~\cite{trauble2023discrete, van2017neural} have been explored with the aim of localizing updates and reducing interference between tasks without full model expansion. In this context, the Discrete Key-Value Bottleneck (DKVB) was introduced as an efficient mechanism for class-incremental learning, originally in computer vision~\cite{trauble2023discrete}, relying on a fixed set of discrete key–value pairs that are updated in an input-dependent manner, and later adapted to NLP~\cite{diera2025efficient}. 
Prior work demonstrates that DKVB can reduce forgetting without explicit replay or parameter isolation~\cite{diera2025efficient}. 
Since discrete codebooks are often used unevenly, with some keys being activated frequently while others remain underutilized, key utilization is an important analysis aspect in DKVB-based continual learning.

\section{The Discrete Key-Value Bottleneck (DKVB)}

\begin{figure*}
    \centering
    \includegraphics[width=1.0\linewidth]{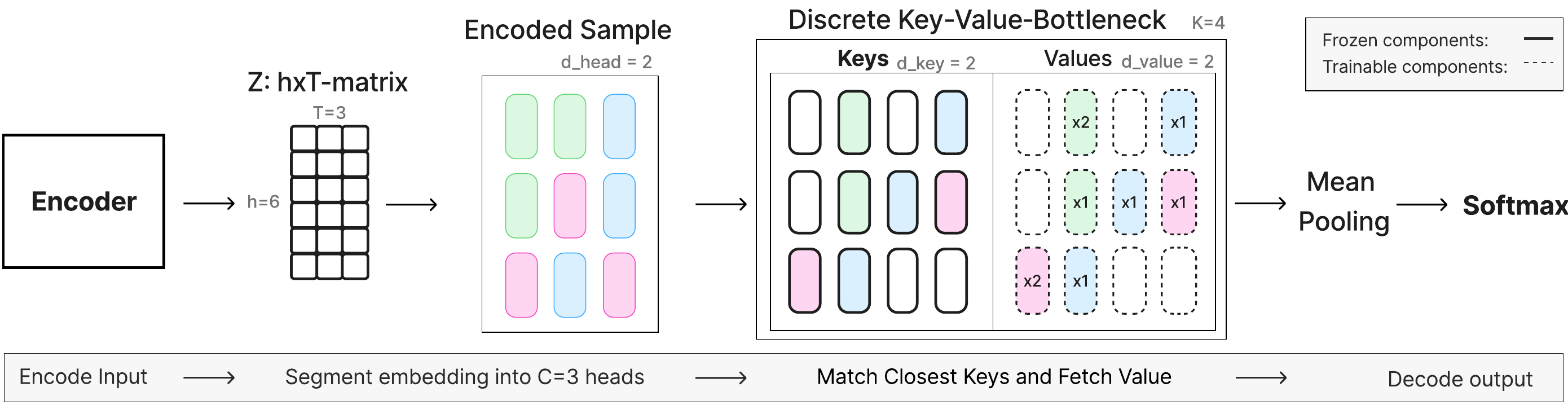}
    \caption{Overview of DKVB architecture in the NLP context. The encoder converts text into continuous representations, which are projected through a discrete key-value bottleneck and then aggregated into a compact representation from which the decoder derives the final class prediction.}
    \label{fig:bottleneck}
\end{figure*}

The Discrete Key-Value Bottleneck (DKVB) is an architecture designed to tackle continual learning challenges through structured information processing.
The functional principle of DKVB follows a strict encode-process-decode paradigm. 
In the encoding stage, the input is transformed into a continuous representation by an encoder such as BERT \cite{diera2025efficient}. This representation is then passed through the discrete bottleneck during the Process stage, where it is mapped onto a limited set of key-value pairs \cite{diera2025efficient, van2017neural}. 
This step functions as a filter that allows only relevant, discrete information to pass while reducing the noise inherent in continuous signals \cite{trauble2023discrete, diera2025efficient}. Finally, in the decode stage, a decoder uses the retrieved values to generate the final prediction for the specific task. 
The functional structure of the DKVB architecture in the NLP setting is shown in Figure \ref{fig:bottleneck}. 

Although the architecture is fundamentally model-agnostic, it is not fully
task-agnostic (as it is designed primarily for classification tasks).
Applying it to NLP tasks requires specific adaptations \cite{diera2025efficient}. Since language inherently has a discrete structure, integrating such a bottleneck offers a promising way to improve model stability in sequential tasks without relying on memory-intensive replay buffers or continuously expanding architectures \cite{diera2025efficient, van2017neural}. The following sections describe in greater detail the technical components of this architecture, as well as the adaptations necessary for NLP.

\subsection{Base Architecture and Key Initialization}\label{sec:3.1}
The DKVB architecture follows three steps: encode input, process via a discrete bottleneck, and decode \cite{trauble2023discrete, diera2025efficient}. An encoder model (e.\,g., BERT \cite{devlin2019bert}) transforms an input sequence $x$ into a contextualized representation $z \in \mathbb{R}^{T \times h}$, where $T$ is the token dimension and $h$ is the hidden dimension \cite{diera2025efficient}. The processing within the bottleneck is carried out via a quantization step \cite{diera2025efficient, van2017neural}. For each head $i=1,...,C$, the segment $z_t^{(i)}$ selects the nearest key $k_j^{(i)}$ from its codebook of size $K$ based on Euclidean distance, retrieving $v_j^{(i)}\in\mathbb{R}^{d_{value}}$ \cite{diera2025efficient, van2017neural}. The retrieved values are then pooled across all $C$ heads and $T$ tokens and passed directly to the decoder for classification \cite{diera2025efficient}. This discrete lookup ensures localized gradient updates to activated key-value pairs. Since gradient updates are locally restricted to the activated key-value pairs, this enables context-dependent updates that mitigate catastrophic forgetting without explicit task identifiers \cite{trauble2023discrete, diera2025efficient}. The keys are initialized before training using Exponential Moving Average (EMA) \cite{diera2025efficient, van2017neural} on a task-independent corpus such as Wikipedia to ensure broad distribution in the feature space \cite{diera2025efficient}. After this initialization phase, the keys are frozen, allowing them to remain stable against later shifts in the input distribution. Only the corresponding value vectors $v_j^{(i)}$ are updated during task-specific training via gradient descent \cite{diera2025efficient}.

\subsection{Architectural Adaptations for NLP}
The transfer of the DKVB from computer vision to NLP requires specific adaptations to the high-dimensional nature of text representations \cite{diera2025efficient}. In contrast to images, encoders in NLP produce an output of the form $Z \in \mathbb{R}^{T \times h}$, where $T$ denotes the number of tokens and $h$ the hidden dimension with $h = C \cdot d_\text{key}$ \cite{diera2025efficient}. Here, $C$ denotes the number of heads and $d_{\text{key}}$ the dimension of each key.

Another critical design aspect concerns the choice of a pooling strategy. While max-pooling often dominates in computer vision, textual data requires methods that better preserve sequential information. In this context, mean-pooling after the bottleneck has been shown to be superior to CLS-pooling \cite{diera2025efficient}. 

For the prediction step, the decoder can either be parametric (a learnable linear layer for higher expressivity) or non-parametric (applying the softmax function to the averaged value codes). For all experiments in this work, we exclusively use the non-parametric decoder (softmax function) due to its superior performance in~\cite{diera2025efficient}. 

\section{NLP-DKVB Modifications}
\label{sec:methods}

We extend the DKVB architecture for NLP to address our research questions (RQs): Top-$k$ retrieval (RQ~1), dead-key reinitialization (RQ~2), and regression via binning (RQ~3). 

\subsection{Top-\texorpdfstring{$k$}{k}-keys Retrieval}\label{subsec51}

Let $z^{(i)}_t$ be the $(i,t)$-th head of the encoder output. Now we want to use the $k$-next keys instead of just one. Therefore, let $k^{(i)}_{j^*_1},\dots,k^{(i)}_{j^*_k}$ be the $k$-next keys by L2-distance and $v_{j^*_1}^{(i)},\dotsc,v_{j^*_k}^{(i)}$ their corresponding values, where $j^*_n=j^*_n(i,t)$ for $n=1,\dots,k$. We want to define weights $\omega_{1},\dotsc,\omega_{k}$, such that 
 $   \tilde{v}^{(i)}_t= \sum\nolimits_{n=1}^{k} \omega_{n} \cdot v_{j^*_n}^{(i)} / {\sum_{n=1}^{k}\omega_n}$ 
will be used after the bottleneck. Note that the weights $\omega_n$ in general will depend on $i$ and $t$.
For our experiments, we apply reciprocal weighting: 
    $\omega_n=f(z^{(i)}_t,k^{(i)}_{j^*_n})=\|z^{(i)}_t-k^{(i)}_{j^*_n}\|_2^{-1}$.

\subsection{Reinitialization of Dead Keys}\label{subsec53}

In addition to identifying underutilized keys via usage statistics, we implement a stage-wise reinitialization mechanism that operates independently per codebook. During training, key usage statistics are tracked, and after each continual-learning stage, a fixed fraction of keys is selected for reinitialization. More precisely, we compare three alternative selection strategies: unused, least\_used, and age\_based. In the unused strategy, candidates are sampled uniformly from the set of keys with zero usage count. In the least\_used strategy, we directly select the keys with the smallest cumulative usage counts. In the age\_based strategy, we select the oldest keys, \ie the keys that have not been activated for the longest time.

Depending on the selected strategy, reinitialization candidates are determined either from zero-usage keys, from the least-used keys, or from the oldest keys. Reinitialization is performed using the same EMA-based procedure as the original codebook initialization to ensure consistency of the representation space~\cite{van2017neural}. 

We train the bottleneck on a dataset $S_{\text{train}}$ from the set of datasets $S=\bigcup_rS_{\text{train}}^{(r)}$. 
Let $|S_{\text{train}}^{(r)}|=n$. Assume that we record the numbers $N_{ij}^{(r)}$ of key usages for head $i=1,\dots,C$ and key $j=1,\dots,K$, where $C$ is the number of codebook heads and $K$ is the codebook size per head. 
After the first training set $S_{\text{train}}^{(1)}$ was sent through the bottleneck and the values were trained, we obtained the counts $N_{ij}^{(1)}$, \ie how often each key $k_j^{(i)}$ was chosen as the nearest neighbor. 

Now we denote an accumulated key-count matrix as $\tilde{N}_{ij}^{(k)} = \sum\nolimits_{r=1}^{k} N_{ij}^{(r)}$ with $k \in \{1,\dots,R\}$ as the incremental learning stage that has been reached. Additionally, we maintain an age statistic $A_{ij}^{(k)}$ for each key, which denotes the number of training steps since its last activation. Next, a percentage of keys $f \in [0,1]$ is chosen, which will be updated per incremental learning stage and codebook.

If the codebooks correspond to the rows of the matrix, this can be formally understood as selecting keys independently per row. In each codebook, the number of selected keys is
\(m=\max(1,\lfloor f\cdot K\rfloor)\) for \(f>0\). Depending on the strategy, these are the \(m\)-smallest entries of \(N_{ij}^{(k)}\), the \(m\)-largest entries of \(A_{ij}^{(k)}\), or a uniform sample from the zero-usage keys. 
In the case of fewer than \(m\) unused keys in a codebook, the unused strategy falls back to selecting the \(m\) least-used keys. The EMA updates after each stage, then uses $\bigcup_{r=1}^{k} S^{(r)}$ as the training data, i.\,e., the entire continual learning data up to that point. 
During this refit step, only the selected keys are eligible for nearest-neighbor assignment and EMA updates.

We do not reuse the external Wikipedia dataset that was originally used for key initialization (Section~\ref{sec:3.1}).
Instead, the EMA updates during reinitialization are computed on the accumulated training data $\bigcup_{r=1}^{k} S^{(r)}$. The rationale behind this is that the goal of reinitialization is not to maintain a general-purpose language representation but to adapt the key distribution to the task-specific data encountered during continual learning. Using the task data ensures that reinitialized keys become relevant for the current domain and reduces the risk of reintroducing mismatched representations.

\subsection{Regression Tasks via Binning}\label{subsec52}

The goal is to see whether binning could be used to perform regression tasks with the bottleneck, since the base architecture is designed only for classification.
We follow Raffel et al. and cast STS-B from regression to classification~\cite{raffel2020exploring}. The STS-Benchmark (STS-B) provides continuous similarity scores $y \in [0,5]$. 
To enable continual learning, we construct a task-incremental Learning scenario by additionally predicting the MACE-P labels from the IBM 30k Argument quality ranking dataset \cite{gretz2019largescaledatasetargumentquality}. 
The labels in this case are from an interval $[0,1]$. 
Note that the bottleneck architecture in the task-incremental learning setup requires the same number of classes for all tasks~\cite{diera2025efficient}. 
In this case, dataset-specific bin widths must be chosen according to the individual interval lengths, such that the number of classes remains fixed. 
For the baseline experiments (without continual learning), however, we train individually on the tasks, and thus different bin widths can be chosen for each dataset.

For a given label $y$, the corresponding class index $c(y)$ is computed by
$c(y) = \min \left( \left\lfloor \frac{y}{\delta} \right\rfloor,\, B-1 \right)$, 
with $y$ as the label, $B$ equidistant bins, and $\delta$ the bin width of the corresponding task.
The DKVB output $v \in \mathbb{R}^{B}$ is then passed to the softmax function
that produces class probabilities $\hat{p} = \mathrm{softmax}(v)$.
Training is performed as a standard classification task, with the number of bins as the number of classes. 

At evaluation time, the discrete prediction is mapped back to a continuous score using the expected value $\hat{y} = \sum_{c=0}^{B-1} \hat{p}_c \cdot s_c$, where $s_c$ denotes the representative value of class $c$. For our later experiments, $s_c$ will always be the bin midpoint. Here, $c$ denotes all $B$ discrete classes.

\section{Experimental Setup}
We first detail the datasets and continual learning protocols, followed by the specific training procedures for each architectural modification, the baselines used for comparison, the hyperparameter choices, and the evaluation metrics.

\subsection{Datasets}\label{subsec:datasets}

Since we extend the research of Diera \etal~\cite{diera2025efficient} by changing the architecture, the same datasets will be used, when possible, to achieve a good performance comparison.
Furthermore, since binning was not done in the original DKVB for NLP, we will use additional datasets for this research question.

\subsubsection{Datasets for Key Initialization}

We use the same sample from the English Wikipedia dataset (which can be downloaded at \cite{cahya_wikipedia_simple_en}) used in Diera et al \cite{diera2025efficient} to obtain comparable results. 

\subsubsection{Datasets for the Incremental Learning stages}

We follow the approach of \cite{diera2025efficient} by using the DSC dataset (see \cite{10.1007/978-3-030-67664-3_41}) for Domain Incremental Learning (DIL), the 20NG dataset (see \cite{LANG1995331}) for Class Incremental Learning (CIL), and the GLUE dataset (see \cite{wang-etal-2018-glue}) for Task Incremental Learning (TIL).
The goal is simply to conduct the same experiments as in Diera et al \cite{diera2025efficient}, only with small architecture changes to the bottleneck.
For DIL, we use 10 subsets provided by the DSC dataset, containing product reviews and a sentiment label. Each subset consists of up to 4,000 training, 500 validation, and 500 test samples.
For CIL, a sequence of 10 tasks, each with two classes, is created. The tasks are from the 20NG dataset.
For TIL, four task types from the GLUE dataset are used, called the 4GLUE dataset~\cite{diera2025efficient}. 
The different subsets used are the RTE, MRPC, SST-2, and QQP datasets, which test natural language inference, semantic textual similarity, sentiment analysis, and question answering, respectively.

\subsubsection{Datasets for Binning}

For our experiments on applying the DKVB architecture to binning, we use both the STS-B (Semantic Textual Similarity Benchmark) subset of the GLUE dataset \cite{wang-etal-2018-glue} and the IBM Argument Quality Ranking dataset \cite{gretz2019largescaledatasetargumentquality} to create a new Task Incremental Learning scenario. 
STS-B consists of two sentence pairs that have been continuously labeled on the interval $[0,5]$, based on their similarity.
It contains 5,749 training, 1,500 validation, and 1,379 test samples.
Since the test labels are not openly accessible, we construct new splits, where the original train split becomes the new train and validation splits with a fraction of 0.9/0.1 of the original split each, and the validation split becomes the new test split, leading to a new distribution of 5,174/575/1,500 samples for the splits, respectively. 
The IBM dataset contains two different regression labels, both from an interval $[0,1]$, to evaluate the quality of an argument. It consists of 30,497 topic-argument pairs, distributed into splits with sizes 20,974/3,208/6,315. Since the test labels are accessible, the original splits are used. The different regression labels are the MACE probability (MACE-P) and Weighted-Average (WA), which output a label from the interval based on initial discrete human annotations. 

\subsection{Procedure}

We use \texttt{bert-base-uncased} as a frozen encoder, with a sequence length of either 128 or 256 tokens, depending on the dataset. Token representations are passed through the discrete bottleneck, mean-pooled over the token dimension after the bottleneck, and finally mapped to class logits by the non-parametric softmax decoder over the value codes. The continual learning scenarios (DIL, CIL, TIL) and corresponding datasets (DSC, 20NG, 4GLUE) follow the definitions in Section~\ref{subsec:datasets}, and we use the same training/validation/test splits as in the original DKVB study. Unless stated otherwise, we adopt the same optimizer settings (batch size, learning rate, number of epochs) as reported in Diera \etal~\cite{diera2025efficient}.
Since the task order affects performance, we follow the convention in~\cite {diera2025efficient} and perform 5 runs with randomized sequence orders. 

\subsubsection{Procedure for Top-$k$ Keys (RQ~1)}

We generalize the key retrieval mechanism to retrieve the $k$ nearest keys per head instead of just the closest one (top-$1$).
We keep the encoder, the pooling strategy, and the decoder configuration fixed as described above. For each token segment and codebook head, we compute the Euclidean distance to all keys and select the indices of the $k$-closest keys. 
The associated value vectors are then combined into a single value representation per head using a predefined weighting scheme (e.\,g., inverse-distance weights), which is applied consistently within a run.

The resulting aggregated values are concatenated across heads and are mean-pooled over the token dimension, yielding a compact representation that is fed into the softmax decoder to obtain class probabilities. We evaluate several values of $k$, including the baseline $k=1$ (equivalent to~\cite{diera2025efficient}), to analyze how increasing the number of retrieved keys affects predictive performance, stability, and key-usage diversity across the DIL, CIL, and TIL scenarios. All other hyperparameters are kept identical to the $k=1$ baseline to isolate the effect of the top-$k$ retrieval.

\subsubsection{Procedure for Key-Reinitialization (RQ~2)}

We compare three selection strategies: unused, least\_used, and age\_based, see Section~\ref{subsec53}.
During training, we maintain a usage counter for each key in every codebook, which is incremented when a key is selected as the nearest neighbor (or among the $k$ nearest neighbors in the top-$k$ setting) for any token segment in the current stage. 
After completing an incremental learning stage, we aggregate the usage statistics across all data seen so far and, for each codebook, select a fixed fraction of the least-used keys (e.\,g., $1\%$, $5\%$, or $10\%$) as candidates for reinitialization. In early stages, when many keys have zero usage, we sample uniformly from the set of unused keys. 
Once all keys have been used at least once across stages, we switch to selecting the least frequently used keys with the lowest non-zero usage counts. During training, we maintain a usage counter and an age statistic for each key in every codebook. 
The usage counter is incremented whenever the key is selected as the nearest neighbor for a token segment.
The age statistic records how long a key has not been selected. After completing an incremental learning stage, we select a fixed fraction of keys independently per codebook as candidates for reinitialization. 
 
\subsubsection{Procedure for Binning (RQ~3)}

For the binning experiments, we adapt the DKVB architecture to a regression-style task by casting regression as a multi-class classification problem following Raffel \etal~\cite{raffel2020exploring}. 
We use the STS benchmark (STS-B)~\cite{wang-etal-2018-glue}, where each sentence pair is annotated with a similarity score in the interval $[0, 5]$ and the IBM Argument Quality Ranking dataset \cite{gretz2019largescaledatasetargumentquality}, where the MACE-P labels of each sentence pair are from the interval $[0,1]$. 
We partition these intervals into $B$ equidistant bins 
and map each continuous label $y$ to an integer class index via $c(y) = \min\!\left(B-1,\;\left\lfloor \tfrac{y}{\delta} \right\rfloor\right)$ so that all labels fall into one of the $B$ classes.

To contextualize the performance of the DKVB-based binning approach, we additionally train a BertForSequenceClassification~\cite{hf_bertforsequenceclassification} baseline with the same binning scheme and evaluation protocol. This setup allows a direct comparison between a standard fine-tuning strategy and the discrete bottleneck in terms of regression quality and stability. Note that this baseline is trained on each dataset individually and does not apply continual learning.

We perform five runs on different seeds and provide the average performance as well as the standard deviation. 

\subsection{Baselines}
\subsubsection{Baseline for RQ~1 and RQ~2}

The baselines for our experiments on the top-$k$-key method and key reinitialization are the results reported in Diera et al.~\cite{diera2025efficient}. 
The authors use the same datasets and compare the respective accuracies. 
Since a comprehensive performance comparison with other continual learning methods beyond DKVB has already been conducted in Diera \etal~\cite{diera2025efficient} using identical datasets and evaluation protocols (see Table~2 in that paper), all key comparisons are consolidated in our results tables.

\subsubsection{Baseline for RQ~3}
We compare to a binning approach that simply fine-tunes BertForSequenceClassification on each of the two datasets individually. 
Therefore, the baseline does not use continual learning and is mainly there to determine an upper bar, \ie to evaluate the applicability of binning for the two datasets in general.

\subsection{Hyperparameter Optimization}

\arxivonly{\subsubsection{Reuse of Hyperparameter Values for RQ 1 and 2}}

The dimensionality of the keys $d_{\text{key}}$ as well as the number of discrete key-value pairs $C \cdot K$ are important hyperparameters that were already examined by Diera et al.~ \cite{diera2025efficient}. 
The conducted experiments yielded an optimal performance for $d_{\text{key}} \in \{8,12\}$ and a monotonically increasing performance with $C \cdot K$.

These hyperparameter values will be reused in our continual-learning DKVB experiments. 
We fix the bottleneck configuration to the setting used in the implemented model, namely \(K=4,096\) keys per head and \(d_{\text{key}}=12\).
Since the hidden size of \texttt{bert-base-uncased} is \(768\), this yields \(C=64\) heads. 
Unless stated otherwise, we further use mean pooling after the bottleneck, segmentation along the hidden dimension, and an EMA decay of \(0.2\).

Across all continual-learning DKVB experiments under RQs 1 and 2, we use a frozen \texttt{bert-base-uncased} encoder, the non-parametric softmax decoder, a training batch size of \(16\), an evaluation batch size of \(128\), and train for \(10\) epochs per task. 

Although hyperparameter optimization has already been done in Diera \etal~\cite{diera2025efficient}, both the application of the bottleneck for binning and the datasets used in RQ~3 are new.
Thus, we conducted our own detailed hyperparameter optimization.
Based on Diera \etal~\cite{diera2025efficient}, we optimize the bottleneck architecture for the learning rate, pooling strategy (CLS- vs. mean-pooling), and additionally the bin-width.
Since high learning rates of $1e-1$ performed best for applying the non-parametric decoder on the bottleneck values~\cite{diera2025efficient}, the learning rates were tested in $\{5e-2,1e-1,2e-1\}$. 
For the bin width $\delta_{STS-B}$ of STS-B, a testing range $\{0.1,0.2,0.25,0.5,1\}$ was chosen, since choices from that range led to good performance in early testing. 
Note that the bin-width for the IBM dataset was chosen as $\delta_{IBM}=\frac{\delta_{STS-B}}{5}$ to fix the number of classes for both tasks. 

\subsection{Metrics}
The evaluation metrics for classification tasks are accuracy and Average Accuracy (AA).
Since our implementation of binning uses the bin midpoints to get back a continuous score, the performance will also be measured as a regression task. 
The metrics used are the Pearson and Spearman correlations. 

\section{Results}

\subsection{Results: Top-\texorpdfstring{$k$}{k} keys (RQ 1)}\label{sec:topk_results}

\begin{figure}[t]
    \centering
    \includegraphics[width=1\linewidth]{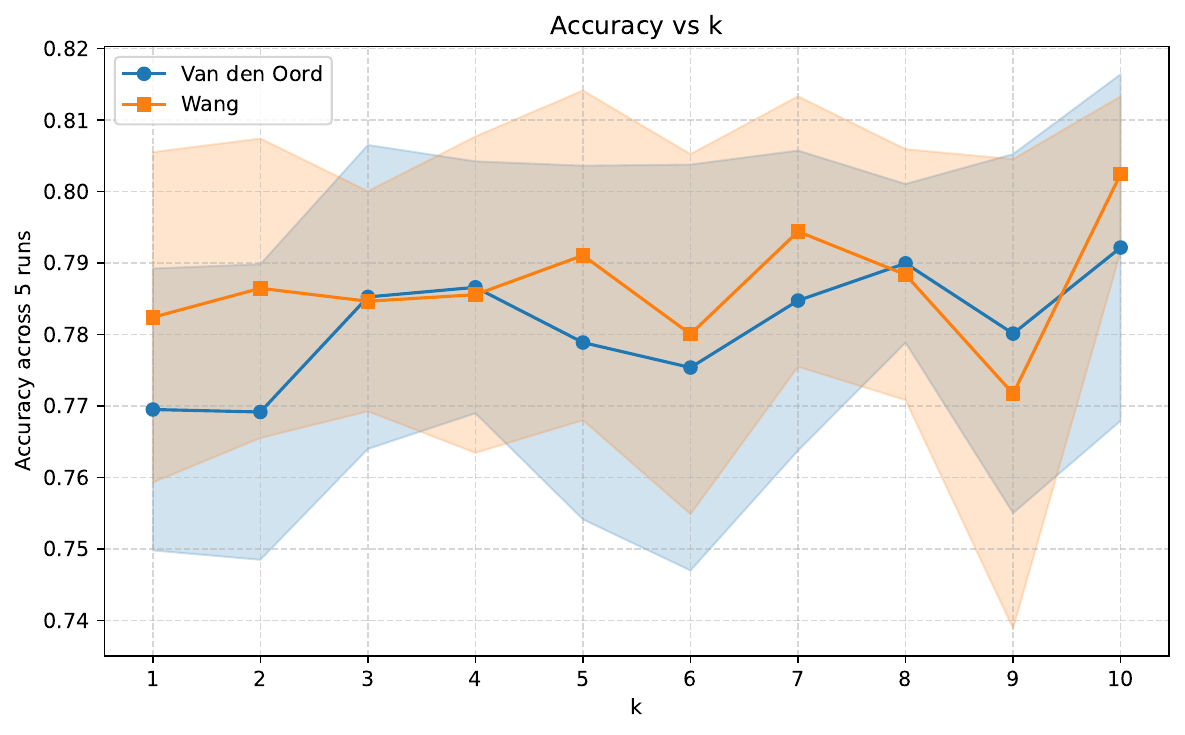}
    \caption{Average accuracy over 5 runs (y-axis) vs $k$ (x-axis) for the DIL-scenario. The shaded areas indicate the standard deviations across 5 runs. We used the reciprocal weighting scheme.}
    \label{fig:accuracy_vs_k_dil}
\vspace{0.1cm}
    \centering
    \includegraphics[width=1\linewidth]{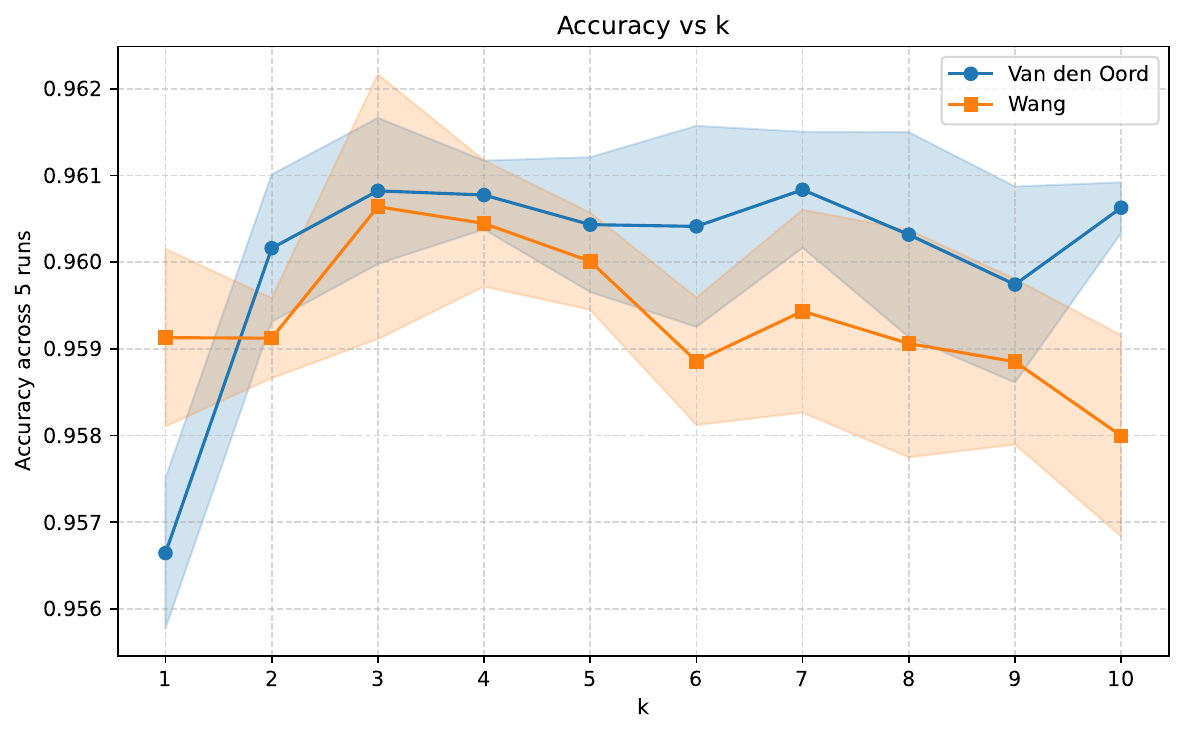}
    \caption{Average accuracy over 5 runs (y-axis) vs $k$ (x-axis) for the CIL-scenario. The same applies as above.}
    \label{fig:accuracy_vs_k_cil}
\vspace{0.1cm}
    \centering
    \includegraphics[width=1\linewidth]{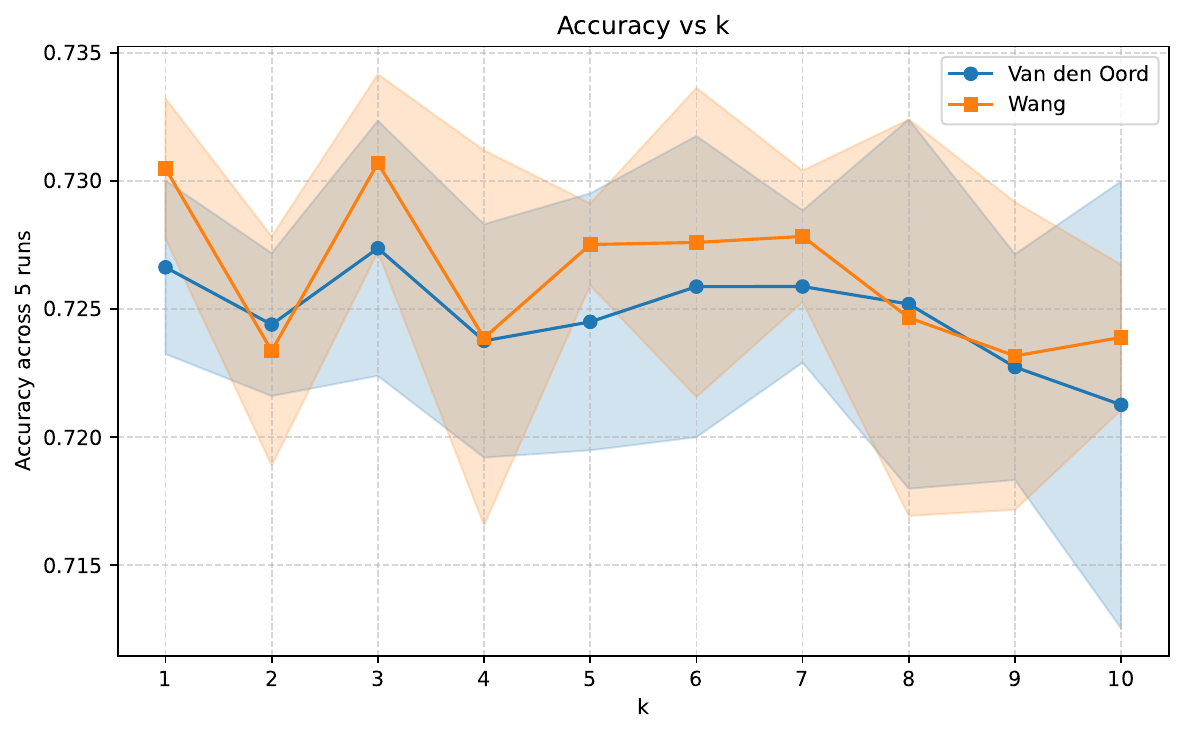}
    \caption{Average accuracy over 5 runs (y-axis) vs $k$ (x-axis) for the TIL-scenario. The same applies as above.}
    \label{fig:accuracy_vs_k_til}
\end{figure}

The results of the top-$k$ key selection are shown in Figures~\ref{fig:accuracy_vs_k_dil} to \ref{fig:accuracy_vs_k_til}. 
We tested $k\in\{1,\dots,10\}$, together with the reciprocal weighting schemes described in Section \ref{subsec51}. In addition, we used two different sets of keys: one set was initialized using the ``Pseudo''-EMA approach from \cite{diera2025efficient} on a simple English Wikipedia dataset consisting of 205,328 samples. 
We call this ``Pseudo''-EMA approach in the following \textit{Wang}, who implemented it; see~\cite{lucidrains2026vectorquantize}.
The second set was initialized on the same simple English Wikipedia dataset, but using the EMA as intended by van den Oord~\cite{van2017neural}.
We call this original EMA the \textit{Van den Oord}.
In all three CL scenarios, we first compare our results with the existing work of Diera et\,al~\cite{diera2025efficient} by considering the values for $k=1$ under the two key initializations by Wang~\cite{lucidrains2026vectorquantize} and Van den Oord et\,al~\cite{van2017neural}.

In the DIL scenario, see Figure~\ref{fig:accuracy_vs_k_dil}, we obtain mean accuracies of 78.24\% (Wang) and 76.96\% (Van den Oord) for $k=1$. Both scores are below the result of Diera et\,al~\cite{diera2025efficient} who report a score of 82.12\%. 
This discrepancy could be due to different task orders. The standard deviations are approximately $\pm2\%$, which is also much higher than in \cite{diera2025efficient}, where a standard deviation of 0.2\% is reported. There is no clear difference in accuracy between the keys by Wang and the keys by Van den Oord, although the former led to 99\% key usage, whereas the latter led to only 50\% key usage. 
Similar key usage statistics are observed in the CIL and TIL scenarios. 

The best key selection in the DIL scenario is obtained for $k=10$ with a mean accuracy of 80.25\% (Wang), which is an improvement of 2 percentage points over the default case $k=1$. When using the Van den Oord keys, the best result is also obtained for $k=10$ with a mean accuracy of 79.22\%. In general, the mean accuracy tends to increase slightly with larger $k$, but the trend is not monotonic.

In the CIL scenario, depicted in Figure~\ref{fig:accuracy_vs_k_cil}, we achieve mean accuracies of 95.91\% (Wang) and 95.66\% (Van den Oord) for $k=1$, which is much closer to the result reported in \cite{diera2025efficient} (96.30\%). Standard deviations are smaller in this scenario, at approximately $\pm0.1\%$, indicating less variability across the five runs. The parameter $k$ has less influence than in the DIL scenario, as also reflected by the scale of the y-axis. The choice between the two types of keys does not have a clear influence on the mean accuracy.

Here, we obtain the best accuracy for $k=3$ with keys initialized using the EMA implementation by Wang (96.06\%) and with the EMA by Van den Oord (96.08\%). This represents an improvement of 0.15 percentage points and 0.42 percentage points, respectively, over the default case $k=1$. After the peak, the accuracy steadily decreases for the keys by Wang but remains roughly at the same level for the keys by Van den Oord.

In the TIL scenario, we also observe a peak at $k=3$ for both types of keys. For the keys by Wang, we achieve a mean accuracy of 73.07\%, while for the keys by Van den Oord, we achieve 72.74\%. This is the smallest improvement over the default case $k=1$, where mean accuracies of 73.05\% (Wang) and 72.66\% (Van den Oord) were achieved with standard deviations of approximately $\pm0.3\%$. After the peak, the accuracy curves for both types of keys steadily decrease. Interestingly, Diera et al.~\cite{diera2025efficient} achieved a mean accuracy of 68.79\%, which is much lower than our results. This may again be attributed to differences in the task orders.

\subsection{Results: Reinitialization of Keys (RQ 2)}

Table~\ref{tab:key_reinit_results} summarizes, for each scenario, the stage-wise key-reinitialization configuration that achieved the highest average accuracy. 
Compared with the corresponding baseline without stage-wise reinitialization, the AA difference was $-0.10$ points in DIL, $+0.55$ points in TIL, and $+0.21$ points in CIL. The largest positive difference was observed in TIL, while DIL did not improve over the no-reinitialization baseline. Table~\ref{tab:key_reinit_results} also reports the time attributable only to the key-reinitialization step itself, excluding the regular training time. For the highest AA configuration in each scenario, this reinitialization time ranged from 2.4\,min to 13.2\,min.

\begin{table}[t]
\centering
\caption{Best-performing stage-wise key reinitialization configuration per scenario. The table reports the baseline Average Accuracy (AA) without stage-wise reinitialization, the best reinitialization fraction $f$, the best strategy, the resulting best AA, the gain over the baseline, and the total stage-wise reinitialization time. All AA values are reported as mean $\pm$ standard deviation.}

\begin{adjustbox}{max width=\columnwidth}
\begin{tabular}{@{}lccc@{}}
\toprule
Scenario & TIL & DIL & CIL \\
\midrule
Baseline (no stage-wise reinit) & 70.02 $\pm$ 0.50 & 82.82 $\pm$ 0.56 & 92.62 $\pm$ 0.43 \\
Best fraction $f$ & 0.05 & 0.10 & 0.01 \\
Best strategy & age\_based & age\_based & age\_based \\
Best AA & 70.57 $\pm$ 0.42 & 82.72 $\pm$ 0.40 & 92.83 $\pm$ 0.21 \\
Gain over baseline & +0.55 & -0.10 & +0.21 \\
Added reinit overhead [min] & 2.4 & 13.2 & 6.0 \\
\bottomrule
\end{tabular}
\end{adjustbox}
\label{tab:key_reinit_results}
\end{table}

\arxivonly{\subsubsection{Key usage analysis} }
\label{sec: Key usage analysis}
To understand when usage-based reinitialization can be beneficial, we analyze the key-usage distribution across all three scenarios. 
All scenarios exhibit strongly skewed, heavy-tailed distributions, which are characteristic of discrete bottleneck models and indicate that only a small subset of keys is used frequently.
Across scenarios, the key-usage distributions remain highly imbalanced under the Diera et\,al. bottleneck configuration with \(262{,}144\) keys. 
In the reinitialization baseline runs, 69.0\% of keys remained unused in DIL, 69.3\% in TIL, and 71.3\% in CIL. 

We investigate how the reinitialization fraction $f$ and the selection strategy affect performance. 
For each scenario, we sweep $f \in \{0.01, 0.05, 0.10\}$  and compare the strategies unused, least\_used, and age\_based, as introduced in Section~\ref{subsec53}. 

For TIL, most reinitialization settings improve over the baseline, with the strongest result obtained for \(f=0.05\) using either least\_used or age\_based. In DIL, all tested reinitialization configurations perform slightly below the no-reinitialization baseline, indicating that stage-wise key refresh does not improve the domain-incremental setting in this configuration. In CIL, the effects are small but positive for \(f=0.01\), with the best result achieved by age\_based. 

The effect of stage-wise key reinitialization clearly differs across scenarios.
In summary, the optimal reinitialization fraction is scenario-dependent, with the best performance at \(f=0.05\) for TIL and \(f=0.01\) for CIL. In DIL, none of the tested reinitialization settings improve over the baseline.

\subsection{Results: Binning with the DKVB (RQ 3)}

The main results for the experiments on handling regression tasks via binning with the bottleneck are summarized in Table~\ref{tab:binning_main_results}. 
The baseline achieved the highest performance for the STS-B dataset, both in terms of Pearson and Spearman correlation. 
The DKVB achieved $r=0.634$/$\rho=0.655$ and the baseline approach achieved $r=0.871$/$\rho=0.870$ for these metrics. The standard deviations were $\sigma_{r}=0.004$/$\sigma_{\rho}=0.007$ and $\sigma_{r}=0.003$/$\sigma_{\rho}=0.002$ for this task for both architectures and both metrics and were thus relatively low. 
In contrast, on the IBM dataset, the final results of the bottleneck were slightly higher than for the baseline. The DKVB achieved correlations of $r=0.492$/$\rho=0.477$, while thebaseline's correlations are $r=0.453$/$\rho=0.461$. 

In general, 
it can be seen that the performance on the IBM dataset is clearly lower than on the STS-B dataset across both architectures. For the IBM dataset, the standard deviation was relatively low for the DKVB but high for the baseline across both metrics, with $\sigma_{r}=0.003$/$\sigma_{\rho}=0.003$ and $\sigma_{r}=0.035$/$\sigma_{\rho}=0.025$, respectively. 

\begin{table}[t]
\centering
\caption{
Performance of the DKVB-based binning approach and the
\texttt{BertForSequenceClassification} binning baseline.
Reported are the averages over five seeds with standard deviation.
}
\label{tab:binning_main_results}
\setlength{\tabcolsep}{3pt}
\renewcommand{\arraystretch}{1.08}
\begin{tabular}{@{}llcc@{}}
\toprule
Dataset & Metric & \shortstack{DKVB\\+ binning} & \shortstack{BERT\\+ binning} \\
\midrule
STS-B & Pearson        & 0.634 $\pm$ 0.004 & 0.871 $\pm$ 0.003 \\
STS-B & Spearman       & 0.655 $\pm$ 0.007 & 0.870 $\pm$ 0.002 \\
IBM-MACE-P & Pearson   & 0.492 $\pm$ 0.003 & 0.453 $\pm$ 0.035 \\
IBM-MACE-P & Spearman  & 0.477 $\pm$ 0.003 & 0.461 $\pm$ 0.025 \\
\bottomrule
\end{tabular}
\end{table}

We analyzed the influence of the bin width on the bottleneck performance. 
We observe that fewer classes in training and thus larger bin widths slightly increased performance across both datasets. 
Performance differed by a range of $0.046$/$0.048$ for STS-B and $0.021$/$0.020$ for IBM for Pearson and Spearman correlation. 
The effect of the binning width on the baseline is not as clear. For the STS-B dataset, performance remained mostly independent of the number of classes/bin width, with a difference in performance of $0.012$/$0.017$. 
On the IBM dataset, the baseline performance changed by a larger margin but without a clear trend. 
The difference in performance in this instance was $0.044$/$0.036$. 

\section{Discussion}

\paragraph{Top-\texorpdfstring{$k$}{k} keys (RQ 1)}

The effect of top-$k$ selection depends on the continual learning scenario. In the DIL setting, larger values of $k$ lead to a slight improvement, although the trend is not monotonic. This may indicate that using several keys helps when the input domains change, but the label space remains fixed. In such cases, additional neighboring keys may support transfer across related domains. In contrast, the CIL and TIL scenarios benefit less from higher values of $k$. For both settings, the best performance is obtained at $k=3$, but the improvement over $k=1$ is very small. This indicates that selecting more keys does not substantially improve the model's ability to separate classes or task types.

Another important observation is that the two key initializations behave similarly, even though they differ strongly in key usage. The keys initialized with the Van den Oord implementation lead to much higher key usage than the keys initialized with the EMA implementation by Wang. However, this higher utilization does not result in consistently higher accuracy. This suggests that key usage alone is not a sufficient indicator of downstream performance. Although broader key usage may indicate better coverage of the embedding space, the final performance also depends on whether selected keys are useful for the supervised task.

\paragraph{Reinitialization of Keys (RQ 2)}
The results show that the benefit of stage-wise key reinitialization is highly scenario-dependent and closely linked to the underlying learning dynamics. Across all three scenarios, the key usage distribution is strongly skewed, with roughly 69--71\% of keys remaining unused in the reinitialization baseline runs (see Section~\ref{sec: Key usage analysis}).
Across scenarios, the strategies (unused, least\_used, age\_based) yield very similar results. 
The computational overhead remains low (2.4\,min to 13.2\,min total), positioning stage-wise reinitialization as a lightweight extension, but one whose benefit is concentrated mainly in TIL and, to a smaller extent, CIL.

\paragraph{Binning with the DKVB (RQ 3)}

Binning seems to work reasonably well with the bottleneck, but its effectiveness might depend on the dataset. This can be seen in Table~\ref{tab:binning_main_results}, where the experiments yielded noticeably lower performance on the STS-B dataset, but even slightly higher performance on the IBM dataset compared to the baseline.
A possible advantage of the DKVB could be its relatively low seed-dependence compared to the baseline and thus possibly high robustness to its initial parameters while applying binning, as was observed for both datasets in the main experiments by the low standard deviation for both datasets. 
Meanwhile, the baseline has a much higher standard deviation for the IBM dataset, as can again be seen in Table~\ref{tab:binning_main_results}.
We analyzed the influence of the bin widths on performance, which increases monotonically for the DKVB across both datasets.
This might indicate a real trend rather than random effects. This might be an effect of the DKVB and not a property of the binning, as it was not observed for the baseline.

The pooling type seemed to have a large impact on performance on the DKVB. The slightly better performance on STS-B, but lower performance on the IBM dataset, indicates a noticeable dataset/task dependence of the performance with this parameter. 
It also showed sensitivity to the change from the validation to the test set for the STS-B dataset. 
In the hyperparameter analysis, CLS pooling was only slightly better than mean-pooling for the STS-B dataset with $r=0.717/\rho=0.691$ instead of $r=0.696/\rho=0.682$ in terms of performance. 
In the main experiments, mean-pooling achieved only the reported $r=0.634/\rho=0.655$, while CLS-pooling can achieve $r,\rho>0.8$ with otherwise similar parameters on the test split. 
These results indicate that the pooling type should also be carefully considered and chosen based on the task before applying a binning approach.

\section{Limitations and Future Work}
First, in our experiments, we used a small Wikipedia dataset to initialize keys, following Diera et al.~\cite{diera2025efficient}.
It would be worthwhile to evaluate the approach on a larger Wikipedia dataset, or more generally on additional datasets, provided that sufficient time and computational resources are available. This would help assess the robustness of the observed effects across different data sources and scales.

Additional weighting strategies could be explored. In particular, an exponential weighting scheme could be investigated as an alternative to the reciprocal-based variant used so far to better control the influence of more relevant entries. 
The number of keys could be further examined since our experiments suggest that the optimum may lie at a relatively small number. Since the number of keys actually used is rather low, one would have to choose an even smaller value in order to observe any difference. It would be interesting if such a choice could further stimulate the bottleneck to learn key-value pairs that generalize even better due to the limited capacity provided.

Further binning experiments could yield additional information on which task types the bottleneck achieves good results with this approach. 
This is interesting since, in the TIL experiments reported in Table~\ref{tab:binning_main_results}, the bottleneck performed worse on one dataset but better on the other dataset.

Another interesting extension would be to move beyond strict task boundaries. Instead of relying only on keys and values from the current task, future work could investigate whether incorporating information from other tasks improves generalization or supports more stable knowledge transfer. 

\section{Conclusion}
This work extended the Discrete Key-Value Bottleneck (DKVB) for continual learning in NLP along three dimensions: top-$k$ key retrieval, usage-based key reinitialization, and regression via binning.
For top-$k$ retrieval (RQ 1), small gains are observed in some cases, especially in the DIL scenario, the results do not indicate a consistent advantage for larger values of $k$.
We observed the highest mean accuracy scores for $k=3$ with an improvement of 1.5 points in DIL, between 0.1 and 0.4 in CIL, and a negligible difference for TIL.  
Thus, optimizing the choice of $k$ may be worth in some specific settings.
For key reinitialization (RQ 2), stage-wise refresh of underutilized keys shows scenario-dependent effects. 
Selection strategies are secondary to the reinitialization fraction \(f\), supporting the view that reinitialization mainly affects codebook capacity utilization rather than directly countering forgetting. 
For regression via binning (RQ 3), the bottleneck showed reasonable performance in the TIL setting. 
The performance was lower for the task evaluating Semantic Textual Similarity, but slightly higher for the task evaluating Argument Quality Ranking. 

\section*{Acknowledgment} Co-funded by the Deutsche Forschungsgemeinschaft (DFG) as part of the
CodeInspector Project - 504226141.

\bibliographystyle{ieeetr}
\bibliography{references-short}

\end{document}